\documentclass{article}
\ifdefined\pdfminorversion\pdfminorversion=7\fi
\ifdefined\pdfsuppressptexinfo\pdfsuppressptexinfo=15\fi
\usepackage{preprint,times}
\usepackage{amsfonts,bm,xcolor}

\usepackage{amsmath,amssymb}
\usepackage{booktabs}
\usepackage{tabularx}
\usepackage{array}
\usepackage{alphalph}
\usepackage{graphicx}
\graphicspath{{figures/}}
\usepackage{microtype}

\usepackage[pdfusetitle]{hyperref}
\usepackage{url}
\hypersetup{hidelinks,pdfauthor={Qunjie Huang and Weina Zhu}}

\title{What Does Comparing Supervision Targets Identify? Separating Supervised Vectors from Candidate Weighting}
\author{Qunjie Huang\quad Weina Zhu\textsuperscript{*}\\[2pt]
{\normalfont Yunnan University, China}\\
{\normalfont\small\texttt{huangqunjie@stu.ynu.edu.cn}\quad
\textsuperscript{*}Corresponding author: \texttt{zhuweina@ynu.edu.cn}}}
\begin{document}
\maketitle
\raggedbottom

\begin{abstract}
In symmetric contrastive training, target vectors specify what to match and
influence the weight of each candidate in the update. Can a target that performs poorly
under ordinary training still help if we change only how those weights
are computed? We trained separate electroencephalography (EEG) models for
20 participants. For each participant, we combined scores across three seeds
and ranked 166 concepts using model-specific neural templates. These concepts
had been used in model development. Rescaling
the coordinates of a reference target worsened the mean rank of the
correct concept by 1.09 positions. Keeping the rescaled vectors but
computing the weights from the reference instead improved mean rank by
0.40 positions relative to the same baseline. Matching the lengths of
the AdamW updates alone did not recover this gain. The reversal occurred
for a constructed target. For two targets derived from unblurred or
cropped images, the evidence did not establish a loss under ordinary
training. This counterexample shows why attributing a target's
disadvantage to its vectors requires testing the weighting rule as well.
\end{abstract}

\section{Introduction}

When one supervision target outperforms another, what does the comparison
establish about the information it supplies? Target design adapts teacher
outputs to student capacity \citep{qian2025goodteacher}, filters image detail,
or compresses visual features \citep{wu2025ubp,wu2026ats}. Yet changing a
target can change both what a learner matches and how examples shape its
updates. A gain supports selecting the resulting training configuration;
attributing it to the supervised vectors requires separating these roles.
We study this distinction in an electroencephalography (EEG) experiment.
A model maps the brain response to each image into a visual feature space.
To rank candidate concepts, we compare this output with a template for
each concept, formed by averaging the model's outputs for other images
of that concept. Each model therefore supplies its own templates.

In \emph{sample-coupled objectives}, one example's loss depends on other
examples. Targets supply both supervised vectors and the similarities that
determine \emph{candidate weights}, the coefficients combining compared
vectors in an update. Holding the loss formula fixed therefore need not hold
its induced weights fixed. We call improvement over reference supervision
under a specified treatment \emph{positive adoption}; its practical value
also depends on effect size and treatment cost.

Prior work already separates supervision and weighting. DKD uncouples
non-target knowledge transfer from teacher confidence \citep{zhao2022dkd};
CSD matches logit differences under vocabulary-pair weights
\citep{kim2026csd}; contrastive coordinate-wise optimization separates pair
weights from representation updates \citep{tian2022coordinate}. Coupling and
temperature controls \citep{yeh2022decoupled,huang2023macl}, teacher similarity
distributions \citep{zheng2021ressl,denize2023sce}, and teacher-guided triplet
reweighting \citep{ye2020refilled} establish related weighting mechanisms.

Our distinguishing contrast keeps a new target's paired and candidate
vectors, restores reference supervision only in the weighting input, and
compares both treatments with the \emph{same reference}. Improving on ordinary
weighting could merely reduce harm; our primary result crosses that common
baseline from harmful to beneficial. It is a controlled counterexample to
discarding supervised vectors on the basis of their ordinary adoption effect:
the negative verdict belongs to the tested vector--weighting combination.

\begin{figure}[t]
\centering
\includegraphics[width=\linewidth]{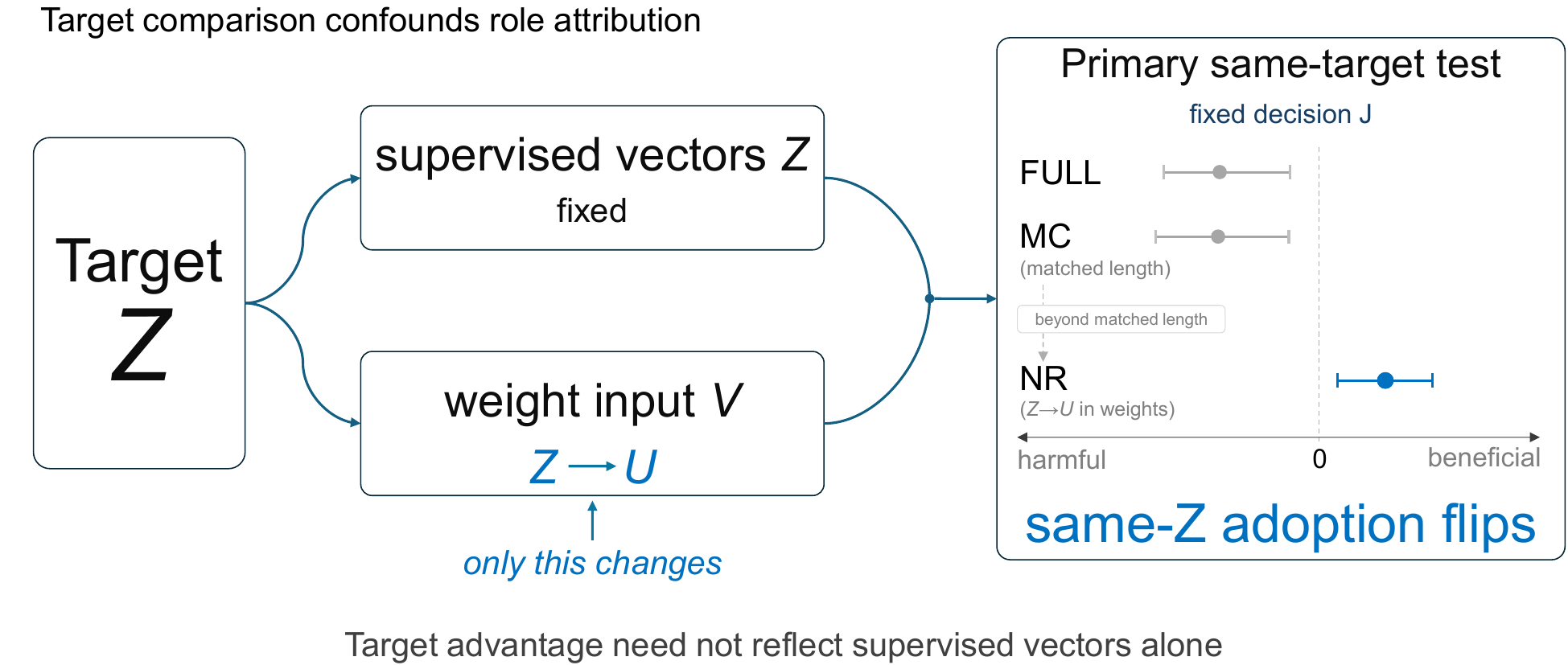}
\caption{
\textbf{Separating target roles can reverse adoption.}
Ordinary comparison changes supervised vectors and their input to candidate
weights. FULL uses $Z$ in both roles; NR (\emph{weight-input replacement})
retains paired and candidate vectors $Z$ but computes weights from reference
$U$. MC retains its own FULL image-parameter update direction while matching
NR's actual AdamW step length. FULL and MC are harmful whereas NR is
beneficial relative to the same reference supervision. The scoring rule $J$
is shared, with model-specific neural templates
(Section~\ref{sec:source-setting}). Effects are normalized rank $\times10^3$;
bars are participant-bootstrap 95\% intervals ($n=20$). NR retains reference
information in weighting. Figures~\ref{fig:reversal-rescue}--\ref{fig:input-interaction}
quantify the intervention and its target/state boundaries.
}
\label{fig:target-policy}
\end{figure}

The example uses a deliberately constructed target $Z$. We multiply half
the coordinates of the reference $U$ by twice the factor applied to the
other half, preserving total squared energy. The experiment holds $Z$
fixed in both the attraction to a paired image and the vectors used to
represent competing images. Only the weights assigned to those vectors
use $U$ (Figure~\ref{fig:target-policy}). This treatment retains reference
information. Its small gain concerns one ranking task on 166 concepts
previously used for model selection.

The other experiments ask when this change helps. For unblurred images,
fitting a temperature to approximate the reference weights and matching
step lengths worked better than directly using those weights. A subsequent
five-crop experiment tested this preference on the same participants
(Figure~\ref{fig:boundaries-state}). We also varied which model supplied
the outputs used to compute the weights (Figure~\ref{fig:input-interaction}).
Neither natural target established a reversal relative to the reference.

\section{Separating target roles and measuring adoption}
\label{sec:adoption}

For $n$ paired examples with $d$-dimensional features, let
$\mathbf{R},Z,U,V\in\mathbb{R}^{n\times d}$ collect learner outputs,
supervised targets, reference targets and weighting inputs, respectively,
in the same batch order. Only learner outputs must have unit length; targets
are fixed during an update. With rows $r_i^\top,v_j^\top$ and fixed scale
$a>0$, define similarities $\ell_{ij}=a r_i^\top v_j$ and candidate weights

\begin{equation}
 W_{ij}(\mathbf{R},V)=\frac12\left(
 \frac{e^{\ell_{ij}}}{\sum_{k=1}^n e^{\ell_{ik}}}
 +\frac{e^{\ell_{ij}}}{\sum_{k=1}^n e^{\ell_{kj}}}\right).
 \label{eq:candidate-weights}
\end{equation}
The fractions normalize similarities across candidate targets and learner
outputs, respectively. Both include the paired entry $i=j$. Their average
need not have unit row sums. The symmetric
image log-partition $P_a$ averages row/column log-sum-exp terms divided by
$a$. Its ordinary-training (FULL) output gradient is
$W(\mathbf{R},Z)Z/n$ (Appendix~\ref{app:sharpening-detail}). We replace only
the weighting input:

\begin{equation}
 g_P(\mathbf{R},V;Z)=\frac1n W(\mathbf{R},V)Z,\qquad V\in\{Z,U\}.
 \label{eq:two-weight-inputs}
\end{equation}
FULL sets $V=Z$; NR sets $V=U$, retaining $Z$ in candidate vectors and
\emph{paired attraction}, the pull toward the matched target. NR recomputes
weights from its own current outputs and stops their gradient during
backpropagation; evolving outputs still affect later weights. Image-loss
scaling, normalization and network derivatives map $g_P$ to parameter
gradients. When $Z=U$, NR matches FULL. Section~\ref{sec:weight-factorial}
separately replaces the state supplying weights while retaining the
receiver's own network and normalization derivatives.

Let $J(f)$ be the score of the model(s) trained under one condition, with
higher values better. For EEG, three seed-specific models are scored jointly
within each participant. Index a trained model by its training rule and fixed target.
Write $f_{\lambda,Z}$ for the ordinary target-$Z$ models with
the image partition omitted ($\lambda=0$) or included ($\lambda=1$, FULL)
in Equation~\ref{eq:matched-partition}, with
architecture, data and training budget matched. Let $Z_0$ be the reference
($Z_0=U$ in the main EEG tests), and $f_{{\rm NR},Z}$ use NR. Define

\begin{equation}
 \begin{aligned}
 D_\lambda   &= J(f_{\lambda,Z})-J(f_{\lambda,Z_0}),\\
 I           &= D_1-D_0,\\
 R           &= J(f_{{\rm NR},Z})-J(f_{1,Z}),\\
 D_{\rm NR}  &= J(f_{{\rm NR},Z})-J(f_{1,Z_0}).
 \end{aligned}
 \label{eq:adoption-contrasts}
\end{equation}
$D_\lambda$ measures adoption under each loss; $I$ measures its change on
partition insertion. $R$ is NR's gain over FULL, while $D_{\rm NR}$ is its
gain over reference supervision. The identity
$D_{\rm NR}=D_1+R=D_0+I+R$ shows why $R>0$ can coexist with negative
adoption. It compares final scores, not causal shares along different
trajectories. In $D_{\rm NR}$, both learners use the rule $W(\mathbf{R},U)$,
but their realized weights can differ as their outputs evolve. Thus
$D_1<0<D_{\rm NR}$ identifies benefit under reference-informed weighting,
not a treatment-independent value of $Z$.

The matched-length control (MC) rescales its own FULL AdamW image-parameter
update to NR's actual step length while retaining its direction. Define
$S=J(f_{{\rm NR},Z})-J(f_{{\rm MC},Z})$ and, for treatment $m$,
$D_m(Z)=J(f_{m,Z})-J(f_{1,Z_0})$. Here $m$ denotes a rule that
includes the partition, with $f_{{\rm FULL},Z}=f_{1,Z}$ and
$D_{\rm FULL}(Z)=D_1(Z)$. The temperature control (TC) projects
reference weights onto separately scaled target-similarity distributions
for each row and column, then matches NR's actual step length
(Section~\ref{sec:response}). Preference
$H(Z)=D_{\rm NR}(Z)-D_{\rm TC}(Z)>0$ favors NR over TC; $D_m(Z)>0$
instead denotes positive adoption.

\section{EEG learning task and evaluation}
\label{sec:source-setting}

Alljoined \citep{xu2025alljoined} provides 20 participants, 1,488 fitting
concepts and 166 evaluation concepts, each with ten images. Evaluation
concepts were exposed during earlier model development; Table~\ref{tab:evidence-roles}
records each comparison's history. The design evolved in stages. The FULL results informed the choice of
NR and MC. We fixed these interventions before training their models.
Intervals for these contrasts condition on the chosen design and do not
adjust for selection across earlier experiments.

Participant-specific multilayer perceptrons (MLPs) map repeat-averaged EEG to
independent visual and text branches \citep{liu2026bvsa}, with equally
weighted losses and unchanged text supervision. Visual targets use
1,024-dimensional features from a fixed OpenCLIP ViT-H/14 encoder
\citep{cherti2023openclip}. For each participant/seed, reference $U$
unit-normalizes each image's mean target from an earlier baseline run through
its selected stopping epoch. Within each of three seeds, treatments share initialization,
batches, dropout streams and the inherited epoch. Training and
CNN-extension details are in Appendices~\ref{app:reducer} and
\ref{app:weight-architecture}.

For each seed and image position, a concept template is the unit-normalized
mean output for its other nine images. The held-out position is excluded
from every candidate template. Cosine scores are averaged across seeds
\emph{before} ranking 166 candidates. Correct-concept rank $r$ gives
$1-(r-1)/165$, with 1 best, 0 worst, chance 0.5 and average ranks for ties.
$J$ averages over concepts and images. Each model supplies both queries and
templates: adoption measures cross-image ranking under this fixed rule on
exposed concepts. Section~\ref{sec:design} separately tests a fixed external
decision model.

A condition qualifies when intervals for its mean advantages over chance
and a cyclic wrong-label control both exclude zero positively. The control
shifts assigned concepts by one place without changing scores or models.
Qualification establishes usable performance, not target adoption.
Participants are independent units; seeds, concepts and images are combined
within participant first. Later temperature/state tests use 19 participants
after predictor development on one participant. We retain prescribed
participant-bootstrap or paired-participant $t$ intervals and stated
multiplicity adjustments; visual tests use paired seeds. An interval
excluding zero resolves direction (Appendix~\ref{app:reducer}).

\section{Adding the log-partition term reverses target adoption}
\label{sec:core}

We construct $T_+$ and $T_-$ by coordinate-rescaling reference $U$. Using
fitting images only, we rank coordinates of a partition-trained reference
model's outputs by between-concept relative to within-concept variance.
For $T_+$, the higher-ranked half receives twice the multiplier of the other
half; $T_-$ reverses this assignment. A global rescaling matches $U$'s total
squared energy, without subsequently normalizing individual vectors.
Identical target tensors are fixed before receiving training and used in
both loss conditions (Appendix~\ref{app:sharpening-detail}).

\subsection{A controlled comparison with the same targets}
\label{sec:matched-partition}

We keep target vectors, unit-output normalization and paired attraction
fixed, adding only the log-partition. Within each loss, the target is
compared with a $U$ reference trained using that loss:

\begin{equation}
 L_{\rm img,\lambda}=\frac1{2n}\sum_{i=1}^n\|r_i-z_i\|_2^2
 +\lambda P_a(\mathbf{R},Z),\qquad \lambda\in\{0,1\}.
 \label{eq:matched-partition}
\end{equation}
Here $z_i$ is the transpose of row $i$ of $Z$, and $\|\cdot\|_2$ is the Euclidean norm.
Through unit normalization, the squared term has the same parameter gradient
as paired attraction. With $\lambda=1$, the gradient equals that of symmetric
cross-entropy divided by $a$. The partition includes paired entries, so their
net contribution may change although the separate attraction coefficient
stays fixed. Scale $a=87.2614$ is fixed by the baseline initialization rule;
batches, stopping and text supervision remain paired, without rescaling the
total gradient.

The prespecified primary requires all reference/$T_+$ conditions to qualify
and participant-bootstrap 95\% intervals supporting $D_0>0$, $D_1<0$ and
$I<0$. $T_-$ is a prespecified reciprocal companion
(Appendix~\ref{app:matched-partition}).

\begin{figure}[t]
\centering
\includegraphics[width=\linewidth]{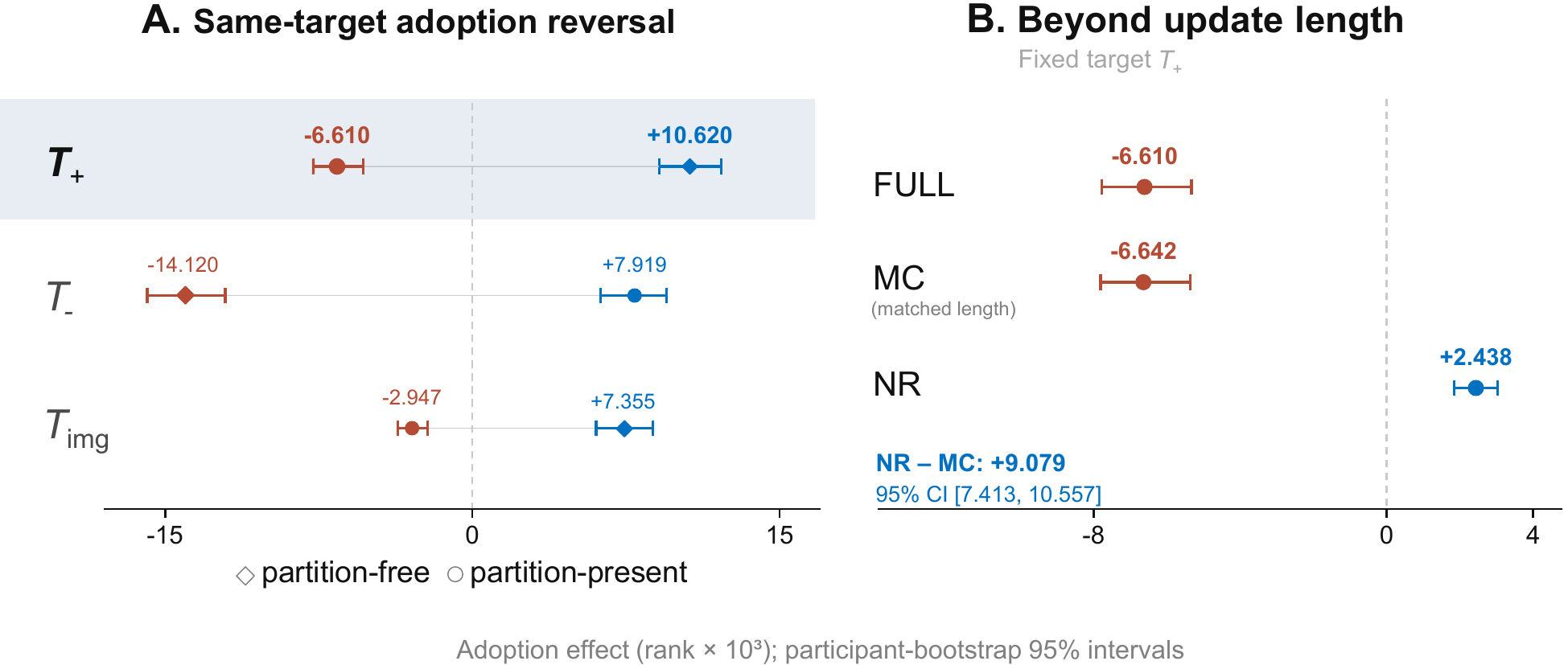}
\caption{
\textbf{Same-target reversal and gain beyond matched update length.}
\textbf{A:} $T_+$ changes from beneficial without the log-partition to harmful
with it; $T_-$ is the reciprocal companion. $T_{\rm img}$ repeats the direction
under an image-based coordinate rule and a disclosed pre-receiving revision
of the success criterion. Diamonds/circles denote partition-free/present;
blue/rust denotes positive/negative effects.
\textbf{B:} FULL and MC remain harmful for $T_+$; NR restores positive adoption.
MC preserves its own FULL direction and AdamW moments while matching NR's
actual image-parameter step norm. NR--MC is $+9.079$ ($[7.413,10.557]$).
Effects are normalized rank $\times10^3$, with participant-bootstrap 95\%
intervals ($n=20$). This tests weighting-input contribution, not unique
mediation or a generally superior loss
(Appendix~\ref{app:weight-intervention}).
}
\label{fig:reversal-rescue}
\end{figure}

The primary criterion passes: $T_+$ benefits without the partition and harms
with it; $I<0$ in $20/20$ participants. $T_-$ reverses in the opposite
direction (Figure~\ref{fig:reversal-rescue}A). The full partition is therefore
sufficient to reverse adoption under this matched protocol.
Section~\ref{sec:weight-path} next retains candidate weighting and replaces
only the target input used to compute its coefficients.

\subsection{Recurrence with coordinates selected from image features}
\label{sec:image-direction}
$T_{\rm img}$ applies the same ranking rule to fixed image-encoder features,
retaining the 2:1 ratio and total-energy rule. After reference results were
known, a disclosed criterion revision separated reversal from quantitative
prediction; targets and forecasts were fixed before receiving training
(Appendix~\ref{app:image-direction}). Adoption is positive without the
partition in $20/20$ participants, negative with it in $19/20$, and $I<0$
in $20/20$ (Figure~\ref{fig:reversal-rescue}A). The reversal recurs, but
partition-present forecasts do not beat zero change at the participant-mean
level and have higher concept-level error.

\section{Changing the weighting input with the target fixed}
\label{sec:weight-path}

Can changing only the target input to candidate weights change adoption?
NR retains $Z$ in paired attraction and candidate vectors, substituting
unmodified $Z_0$ ($U$ here) inside weighting:

\begin{equation}
 g_P^{\rm NR}(\mathbf{R};Z,Z_0)=\frac1n W(\mathbf{R},Z_0)Z.
 \label{eq:identity-weight}
\end{equation}
NR implements this prescribed backward rule by recomputing weights from its
current outputs and holding them constant in backpropagation, with
normalization and network derivatives retained. At
fixed $\mathbf{R}$, the FULL-minus-NR output-gradient difference is
$[W(\mathbf{R},Z)-W(\mathbf{R},Z_0)]Z/n$.

MC first computes its complete FULL AdamW image-parameter update, including
its own gradients, moments and weight decay, then rescales it to the paired
NR step's Euclidean length. It preserves its own direction and moments; the
text branch stays paired and unchanged (Appendix~\ref{app:weight-intervention}).
FULL, NR and MC share the partition-present $U$ reference. FULL and MC remain
harmful for $T_+$, while NR has positive adoption in $19/20$ participants
(Figure~\ref{fig:reversal-rescue}B). The NR--MC advantage excludes the tested
update-length change alone as an explanation of the gain.

\paragraph{Size and meaning of the adoption effect.}
Mean normalized ranks are $0.605576$ for $U$, $0.598966$ for FULL,
$0.598935$ for MC and $0.608014$ for NR. Adoption
$D_{\rm NR}=+0.002438$ has participant-bootstrap 95\% interval
$[+0.001847,+0.003024]$. Multiplying by 165 translates this to approximately
$0.40$ correct-concept rank positions among 166 candidates; NR--MC translates
to $1.50$ positions. These are rank translations, not top-1 gains. The small
but resolved adoption effect establishes the attribution counterexample,
not a cost-adjusted deployment recommendation.

\paragraph{The gradient contribution changed by the intervention.}
At fixed unit outputs $\mathbf{R}$, let $\Delta Z=Z-U$,
$W_0=W(\mathbf{R},U)$ and $W_Z=W(\mathbf{R},Z)$. The partition-present
image-loss output-gradient change from $U$ to $Z$ is exactly

\begin{equation}
 \Delta g_{\rm img}(\mathbf{R})=\frac1n\left[
 \underbrace{-\Delta Z}_{\text{attraction}}+
 \underbrace{W_0\Delta Z}_{\text{candidate vectors}}+
 \underbrace{(W_Z-W_0)Z}_{\text{candidate weights}}\right].
 \label{eq:finite-forcing}
\end{equation}
NR removes the last difference at the same outputs. During training,
normalization, loss scaling and the optimizer map these fields into updates,
and receivers follow different trajectories. This identity alone does not
predict adoption; the after-training comparison supplies that evidence
(Appendices~\ref{app:revision-response-detail}, \ref{app:sharpening-detail}).

\section{Weighting preference depends on the target}
\label{sec:response}

\subsection{Reference-informed temperature projection as a comparator}
TC fits a separate nonnegative inverse temperature in each row and column
of target similarities, minimizing Kullback--Leibler (KL) divergence from
reference weights to the rescaled target distribution at the receiver's
current outputs. KL divergence measures distribution mismatch; larger scales
concentrate weights on higher similarities, while zero gives uniform weights. The fitted distributions
are averaged as in Equation~\ref{eq:candidate-weights}, recomputed each step
and held constant in backpropagation. TC retains $Z$ in attraction and
candidate vectors, then matches the paired NR run's actual AdamW
image-parameter step length. Reported TC effects therefore combine a
reference-informed projection with step-length matching
(Appendix~\ref{app:sharpening-detail}).

\begin{figure}[!ht]
\centering
\includegraphics[width=\linewidth]{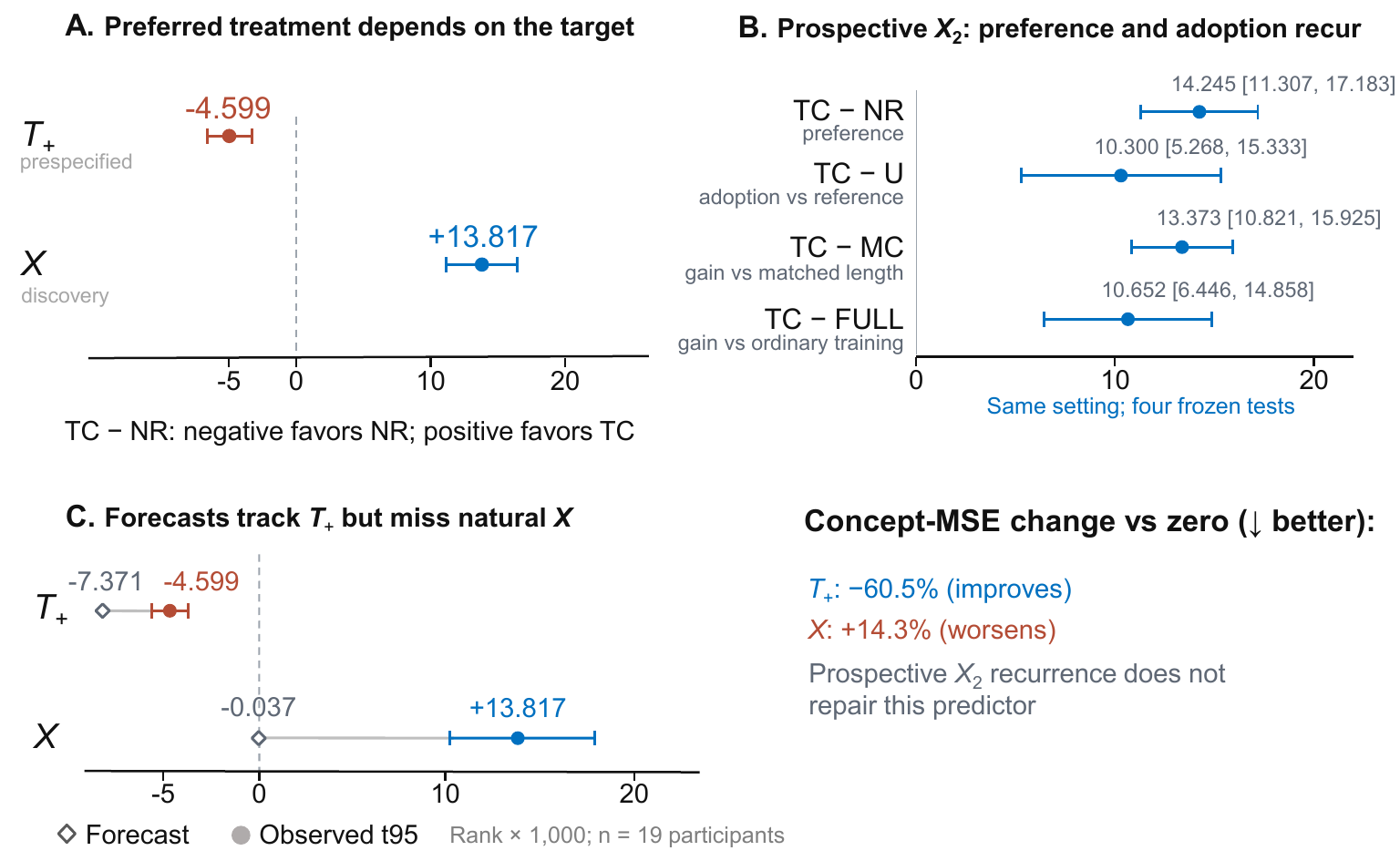}
\caption{
\textbf{Target-dependent preference and prospective recurrence, with a prediction boundary.}
TC projects reference weights onto row/column temperature families and matches
NR's actual AdamW step length.
\textbf{A:} TC--NR equals $-H$; negative favors NR. The prespecified $T_+$ test
favors NR; TC preference for natural $X$ was discovered after the TC runs.
\textbf{B:} For prespecified five-crop $X_2$, ordered comparisons favor TC over
NR, $U$, MC and FULL in the same teacher, population and task setting.
\textbf{C:} Pre-TC-run forecasts (diamonds; no calibrated intervals) miss the
sign for $X$. Concept-MSE improves by 60.5\% over zero change for $T_+$ but
worsens by 14.3\% for $X$. Observed bars are paired-participant 95\% $t$
intervals ($n=19$). $X_2$ does not repair this predictor; its FULL adoption
remains unresolved (Appendices~\ref{app:response-discriminator}, \ref{app:x2-policy}).
}
\label{fig:boundaries-state}
\end{figure}

\subsection{The original natural target favors TC}
$X$ is each unblurred image's unit feature from the same fixed encoder.
Two comparisons on 19 participants were fixed before new TC runs:
$H(T_+)>0$, then $H(T_+)-H(X)>0$. Both pass. The unpredicted $H(X)<0$
shows that $X$ instead favors TC (Figure~\ref{fig:boundaries-state}A).
TC adoption is $+0.008648$ (participant $t$95
$[0.003530,0.013766]$; $15/19$ positive), and TC exceeds FULL and MC.
These latter gains were discovered after the TC runs, with nominal,
unadjusted intervals; FULL and NR adoption remain unresolved
(Table~\ref{tab:response-discriminator}).

\subsection{Preference and adoption recur on a prespecified new target}
\label{sec:x2}
$X_2$ unit-normalizes the mean of five unit ViT-H features, from the four
corner crops and center crop of each fitting image. Targets and test order
are fixed before new FULL/NR/MC/TC runs on the same 19 participants and three
paired seeds, retaining the evaluation, $U$ reference and budget
(Appendix~\ref{app:x2-policy}).

All four ordered participant $t$95 tests favor TC over NR, $U$, MC and FULL;
all conditions pass chance/wrong-label qualification
(Figure~\ref{fig:boundaries-state}B). TC adoption is $+0.010300$, approximately
$1.70$ rank positions among 166 candidates. FULL and NR adoption remain
unresolved. This is prospective recurrence of an empirically motivated
treatment choice within the same teacher, population and task setting.

\paragraph{Prediction boundary.}
The $T_+/X$ comparisons were informed by a first-order predictor through
the full $U$-reference AdamW trajectory
\citep{maclaurin2015hypergrad,franceschi2017hypergrad}. It extrapolates the
local response to the full target change and scores predicted outputs with
the same template rule. Predicted step-length response and the measured NR
lengths used by actual TC training are distinct information sources
(Appendix~\ref{app:revision-response-detail}). The predictor misses $H(X)<0$:
concept-MSE improves over zero by 60.5\% for $T_+$ but worsens by 14.3\% for
$X$, with the respective error direction in $19/19$ participants.
Positive natural-target adoption and the $X_2$ result do not resolve this
quantitative failure (Figure~\ref{fig:boundaries-state}C).

\section{The target-input effect depends on the state provider}
\label{sec:weight-factorial}
Holding $Z=X_2$ in attraction and candidate vectors, we cross the two inputs
to the original $W$ in Equation~\ref{eq:candidate-weights}. A (FULL) and B
(NR) use each receiver's current outputs with weighting inputs $Z$ and $U$;
C and D use a synchronized $U$-reference learner's outputs with those same
inputs. The reference is paired by initialization, batch, dropout and step;
each receiver retains its own trajectory and normalization derivatives.

\begin{figure}[!ht]
\centering
\includegraphics[width=\linewidth]{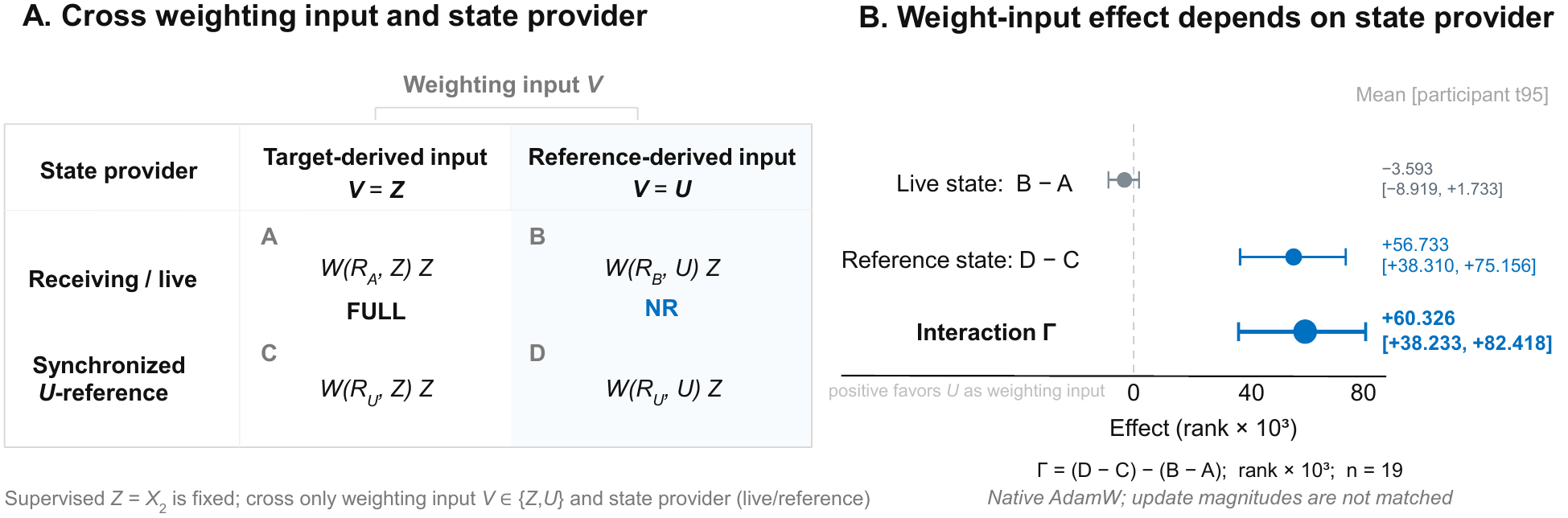}
\caption{
\textbf{The weighting-input effect depends on the state provider.}
\textbf{A:} Supervised $Z=X_2$ stays fixed. A/B use receiving outputs and C/D
synchronized $U$-reference outputs, each with weighting inputs $Z/U$.
Each receiver retains its own trajectory.
\textbf{B:} Positive effects favor $U$ as weighting input:
$B-A=-3.593$ ($[-8.919,+1.733]$) is unresolved;
$D-C=+56.733$ ($[+38.310,+75.156]$) and
$\Gamma=+60.326$ ($[+38.233,+82.418]$) are positive.
$\Gamma>0$ in 18/19 participants. Units are normalized rank $\times10^3$;
bars are paired-participant $t$95. C/D were specified after A/B outcomes,
without a directional forecast. Both have negative adoption. Native AdamW
step lengths are unmatched (Appendix~\ref{app:weight-factorial}).
}
\label{fig:input-interaction}
\end{figure}

The design followed the observed $X_2$ A/B outcomes; C/D were fixed before
their new runs. A/B are reused after exact implementation checks, and the reference and all four receiving
conditions qualify. Let A--D also denote their task scores. With no
prespecified direction, the primary test compares the weighting-input
effects under reference and receiving outputs:

\begin{equation}
 \Gamma=(D-C)-(B-A)=(A-B)-(C-D).
 \label{eq:weight-factorial}
\end{equation}
The participant-mean interaction is positive
(Figure~\ref{fig:input-interaction}B): replacing $Z$ by $U$ has a larger,
resolved benefit under reference outputs; the receiving-state effect remains
unresolved. C and D both remain below $U$ for adoption. All four conditions
use native AdamW without step-length matching, leaving magnitude and
optimizer effects as possible mechanisms (Appendix~\ref{app:weight-factorial}).

A separate TC companion replaces receiving outputs by synchronized
$U$-reference outputs when fitting temperature weights, retaining $X$ and
the same NR step-length control. Adoption changes from positive to negative;
all 15 previously positive participants cross below reference supervision.
Only the reference-output arm is new. This matched-length TC experiment is
distinct from the original-$W$ factorial (Appendix~\ref{app:tc-feedback}).

\section{Intervention gains and target adoption across settings}
\label{sec:design}
\label{sec:mechanism}

Table~\ref{tab:scope-ledger} separates intervention gains $S$ (NR--MC) and $R$
(NR--FULL) from adoption $D_{\rm NR}$ (NR--reference) as targets, encoders,
participants and decision models change. Transfer means recurrence of the
specified effect, not automatic transfer of adoption.

\begin{table}[t]
\centering
\caption{
\textbf{Intervention gain does not imply adoption.}
$S=\mathrm{NR}-\mathrm{MC}$, $R=\mathrm{NR}-\mathrm{FULL}$ and
$D_{\rm NR}=\mathrm{NR}-\mathrm{reference}$.
Prototype $P$ is a unit-normalized class mean; its reference is $X$, versus
$U$ elsewhere. Rows retain their own metric, interval method and independent
unit and are not pooled. Bold estimates have positive 95\% intervals;
intervals containing zero do not establish equivalence.
}
\label{tab:scope-ledger}

\begingroup

\small
\setlength{\tabcolsep}{3.0pt}
\renewcommand{\arraystretch}{1.15}

\newcommand{\resolved}[2]{%
  \shortstack[c]{%
    \(\mathbf{#1}\)\\[-1pt]
    {\scriptsize \(#2\)}}}

\newcommand{\openresult}[2]{%
  \shortstack[c]{%
    \(#1\)\\[-1pt]
    {\scriptsize \(#2\)}}}

\begin{tabularx}{\linewidth}{
@{}
>{\raggedright\arraybackslash}p{0.18\linewidth}
>{\centering\arraybackslash}p{0.145\linewidth}
>{\centering\arraybackslash}p{0.145\linewidth}
>{\centering\arraybackslash}p{0.155\linewidth}
>{\raggedright\arraybackslash}X
@{}
}

\toprule

&
\multicolumn{2}{c}{\textbf{Intervention gain}}
&
\multicolumn{1}{c}{\textbf{Target adoption}}
&
\multicolumn{1}{c}{\textbf{Scope / interpretation}}
\\[-2pt]

\cmidrule(lr){2-3}
\cmidrule(lr){4-4}
\cmidrule(lr){5-5}

\textbf{Condition / unit}
&
\shortstack[c]{
\textbf{$S$}\\[-1pt]
\scriptsize NR--MC}
&
\shortstack[c]{
\textbf{$R$}\\[-1pt]
\scriptsize NR--FULL}
&
\shortstack[c]{
\textbf{$D_{\rm NR}$}\\[-1pt]
\scriptsize NR--reference}
&
\\

\midrule

\addlinespace[5pt]
\multicolumn{5}{@{}l}{
\textbf{I}\quad
\textit{Same EEG task: targets and encoders}
}
\\[-1pt]

\multicolumn{5}{@{}l}{
\scriptsize Neural-template rank $\times10^3$;
participant-bootstrap 95\% intervals
}
\\[0pt]

\shortstack[l]{
$T_{\rm img}$/MLP\\
20 participants}
&
\resolved{+2.929}{[+2.108,+3.728]}
&
\resolved{+2.896}{[+2.075,+3.691]}
&
\openresult{-0.051}{[-0.663,+0.583]}
&
New coordinate rule;
adoption unresolved
\\[4pt]

\shortstack[l]{
$T_{\rm img}$/CNN\\
20 participants}
&
\resolved{+2.262}{[+1.357,+3.252]}
&
\resolved{+2.680}{[+1.709,+3.749]}
&
\resolved{+1.788}{[+0.598,+3.185]}
&
CNN extension;
adoption positive;
capacity not matched
\\[4pt]

\shortstack[l]{
Natural $X$/MLP\\
20 participants}
&
\openresult{-0.013}{[-2.922,+2.803]}
&
\openresult{-3.373}{[-8.137,+1.113]}
&
\openresult{-5.382}{[-11.328,+0.011]}
&
Natural target;
NR gains and adoption unresolved
\\

\addlinespace[8pt]
\multicolumn{5}{@{}l}{
\textbf{II}\quad
\textit{New EEG participants}
}
\\[-1pt]

\multicolumn{5}{@{}l}{
\scriptsize Neural-template rank $\times10^3$;
participant 95\% $t$ intervals; shared stimuli
}
\\[0pt]

\shortstack[l]{
THINGS-EEG2\\
6 participants}
&
\resolved{+1.249}{[+0.453,+2.045]}
&
\resolved{+1.275}{[+0.492,+2.058]}
&
\openresult{-0.412}{[-0.998,+0.174]}
&
New participants;
intervention gains recur;
adoption unresolved
\\

\addlinespace[8pt]
\multicolumn{5}{@{}l}{
\textbf{III}\quad
\textit{Fixed external decision model}
}
\\[-1pt]

\multicolumn{5}{@{}l}{
\scriptsize Top-1 accuracy in percentage points;
participant-bootstrap 95\% intervals
}
\\[0pt]

\shortstack[l]{
Prototype $P$/DINO\\
20 participants}
&
\resolved{+0.093}{[+0.030,+0.154]}
&
\resolved{+0.096}{[+0.027,+0.163]}
&
\openresult{+0.009}{[-0.108,+0.123]}
&
Fixed DINO interface;
top-1 adoption unresolved;
rank adoption negative
\\

\addlinespace[8pt]
\multicolumn{5}{@{}l}{
\textbf{IV}\quad
\textit{Visual-only classification}
}
\\[-1pt]

\multicolumn{5}{@{}l}{
\scriptsize Accuracy in percentage points;
five paired seeds; paired-seed 95\% $t$ intervals
}
\\[0pt]

\shortstack[l]{
CIFAR-100\\
5 paired seeds}
&
\openresult{-0.130}{[-0.302,+0.042]}
&
\openresult{+0.004}{[-0.326,+0.334]}
&
\openresult{-0.094}{[-0.474,+0.286]}
&
Qualified classifier;
intervention gains and adoption unresolved
\\

\bottomrule

\end{tabularx}
\endgroup
\end{table}

For $T_{\rm img}$, NR improves on both controls with the MLP but adoption is
unresolved; the CNN has positive adoption, with architecture and capacity
changing together (Appendix~\ref{app:weight-architecture}). The natural-$X$
row retains the earlier 20-participant NR test, distinct from the later
19-participant TC comparison.

On six new THINGS-EEG2 participants, $S,R>0$ in $6/6$ but adoption is
unresolved. Participants are disjoint from Alljoined; stimuli and prior
information for target design are shared. A separate NR--TC test establishes
mean-score equivalence at the prespecified precision: its 90\% $t$ interval
lies within $\pm0.000606061$ normalized rank (Appendix~\ref{app:rt1-tc}).

The fixed external decision test replaces $X$ by class prototype $P$, holding
the DINOv2 mapping \citep{oquab2024dinov2} and 166-concept gallery fixed.
The mapping used all 1,654 source concepts, including the 166 evaluated here.
Against $X$ supervision, top-1 gains are positive but adoption unresolved;
reference/NR accuracy is about 1.4\% (chance 0.6\%), with ties sharing credit.
The rank companion has negative adoption despite positive intervention
gains (Appendix~\ref{app:weight-natural-prototype};
Table~\ref{tab:adoption-accounting}).

\paragraph{Visual classification with different training and scoring rules.}
The supervised CIFAR-100 experiment uses five paired seeds as independent
units; test images do not supply independent training replicates. All arms pass
prespecified development-accuracy gates, but gains and adoption remain
unresolved (Table~\ref{tab:scope-ledger}). A subsequent fixed-prototype readout
of the same checkpoints also leaves the change in $S$ unresolved
(Appendix~\ref{app:fixed-consumer-moderator}).

A separately frozen follow-up removes training cross-entropy (CE), which fits
predictions to class labels, retaining the fixed prototypes and matching MC to the new NR step lengths. Labels
still construct prototypes and evaluate the task. Reference competence
passes, but $S=-0.014$ percentage points (pp; paired-seed $t$95 $[-0.362,+0.334]$);
the direct change in $S$ versus fixed-consumer CE is also unresolved.
NR--FULL is positive in $5/5$ seeds, $+0.140$ pp $[-0.039,+0.319]$,
while adoption spans zero. This direction signal establishes neither gain
beyond MC, equivalence nor a complete magnitude explanation; positive
visual-only transfer remains open (Appendix~\ref{app:noce-visual-boundary}).

\section{Scope and limitations}
\label{sec:scope}

\paragraph{Evaluation and prediction.}
The main task uses model-specific templates and EEG averaged over repeated
presentations, on concepts exposed during earlier development. Generalization
to unseen concepts, single-trial EEG and a fixed external decision model
requires separate evidence. The DINO test supplies one fixed-interface
comparison, with low absolute accuracy and unresolved top-1 adoption.
The original $X$ adoption result is a discovery; $X_2$ adds one prospective
construction in the same setting. Failed natural-target forecasts leave
prediction of adoption on new targets open.

\paragraph{Training mechanisms.}
The partition reversal is established under the specified scale, batch and
matched training conditions. NR exceeds the tested control of actual update
lengths, while the original-$W$ interaction uses unmatched lengths.
Fixing supervised vectors still allows the learners to follow different
training trajectories. NR and TC retain reference information from $U$ in
weighting; their effects do not isolate the usefulness of $Z$ without that
reference. Output-provider replacement tests the specified reference
learner and, for TC, the chosen NR step-length control. These
interventions do not isolate one unique training mechanism or establish
that receiving-state feedback is necessary across settings.

\paragraph{Transfer and statistical scope.}
The study does not test every target with every encoder, and encoder
changes are not capacity-matched. New EEG participants share stimuli and prior source
information with the original setting. The EEG scope tests require
population advantages over chance and wrong-label controls; they do not
inherit the earlier protocol's full controls using independent EEG repeats
(Appendix~\ref{app:reducer}). The visual tests leave positive transfer
unresolved, without establishing that the effect is specific to EEG.
Reported intervals describe individual contrasts. Ordered testing governs
claims, not simultaneous interval coverage; family adjustments are stated
where applied.
Further boundaries are recorded in Appendices~\ref{app:sharpening-detail}
and \ref{app:boundaries}.

\section{Conclusion}
\label{sec:implications}

In the EEG ranking task, changing the weighting input while holding the
rescaled target vectors fixed moved the correct concept from 1.09 positions
below the reference to 0.40 positions above it on average. Matching the actual
AdamW step lengths left the mean rank below the reference. This result
gives a concrete reason to test how a target affects the weighting of
candidates before discarding its vectors.

The intervention used reference information throughout training. The natural
targets favored a different treatment, and the experiments on new participants
and a fixed external decision rule did not establish a corresponding positive
gain over their respective references. The result concerns attribution
within a controlled comparison. It leaves open how to choose a weighting
rule for an unfamiliar target or improve retrieval on unseen concepts.

\section*{AI use statement}

Generative AI tools assisted hypothesis refinement, experimental design,
mathematical derivation checks, code implementation and validation,
analysis and interpretation of results, literature search, preliminary
figure drafts, manuscript drafting and language editing, and internal
manuscript review. The authors directed the research, made the scientific
decisions, and take
full responsibility for the methods, results, and final manuscript.

\begingroup\raggedright

\endgroup

\clearpage
\appendix
\renewcommand{\thesection}{\AlphAlph{\value{section}}}
\section{Evidence map and selection history}
\label{app:evidence-guide}

The appendix answers four questions: what is held fixed, which comparisons
support the reported adoption effects, where prediction fails, and how far
those effects transfer. Table~\ref{tab:evidence-roles} links these questions
to the main paper. Training and evaluation are specified once in
Appendices~\ref{app:reducer}--\ref{app:sharpening-detail}; result sections
report departures from that shared protocol.

\begin{table}[htbp]
\centering\small
\caption{Main-paper evidence and its exposure history. Prospective status
applies to the indicated new outcomes; the source concepts and prior
experiments were already exposed. EEG units are participants, with three
nested seeds; visual units are paired training seeds.}
\label{tab:evidence-roles}
\setlength{\tabcolsep}{3pt}
\begin{tabular}{p{.21\linewidth}p{.60\linewidth}p{.09\linewidth}}
\toprule
Main anchor & Evidence role and exposure & Details \\
\midrule
Figure 2: component & $n=20$; prescribed $T_+$ test and reciprocal companion. Image-selected recurrence followed a disclosed pre-fit criterion amendment. & \ref{app:matched-partition} \\
Figure 2: NR/MC & $n=20$; fixed-target receiving interventions specified after FULL was known; natural $X$ extrapolation unresolved. & \ref{app:weight-intervention} \\
Figure 3: $T_+/X$ & $n=19$; two ordered TC contrasts prospective. Negative $H(X)$ and positive TC adoption discovered afterward. & \ref{app:response-discriminator} \\
Figure 3: $X_2$ & $n=19$; five-crop construction and four tests frozen after the $X$ discovery, before new receiving fits. & \ref{app:x2-policy} \\
Figure 4: state input & $n=19$; A/B outcomes known; new C/D cells prospective, without a directional forecast. & \ref{app:weight-factorial} \\
Table 1: EEG scope & $n=20$ for architecture/consumer changes; six new THINGS participants share stimuli and source-informed target design. & \ref{app:scope} \\
Section 8: visual scope & Five seeds; later readout/no-CE diagnostics informed by earlier benchmark outcomes, not independent replications. & \ref{app:vision-boundary} \\
\bottomrule
\end{tabular}
\end{table}

The sequence developed adaptively; freezing a new comparison does not make
the project outcome-naive. Throughout, $S={\rm NR}-{\rm MC}$,
$R={\rm NR}-{\rm FULL}$ and $D_{\rm NR}={\rm NR}-{\rm reference}$ retain
their distinct meanings. Intervals spanning zero are unresolved, including
when all units share a sign. Ordered testing governs claims, not simultaneous
interval coverage. The sole mean-equivalence claim has an explicit margin
(Appendix~\ref{app:rt1-tc}).

\section{Shared experimental and statistical protocol}
\label{app:reducer}

\subsection{Data, preprocessing and source exposure}
Alljoined \citep{xu2025alljoined} provides 20 participants, 1,488 fitting
concepts and 166 selection concepts, with ten images per concept
(14,880/1,660 images). EEG repeats are averaged per image. Selection concepts
were used in source-model development; this is an exposed-concept task.

The raw-EDF adapter takes 256 Hz, retains a fixed 32-channel montage,
epochs $[-0.2,1.0]$ s, baseline-corrects through zero, converts volts to
microvolts and resamples to 200 Hz. Samples \texttt{40:240} give the nominal
$[0,1)$ s window. Participant/session-specific multivariate noise
normalization is fitted using source trials only and applied in 32-channel
space before selecting P7, P5, P3, P1, Pz, P2, P4, P6, P8, PO7, PO3, POz,
PO4, PO8, O1, Oz, O2. Inputs are $17\times200$; no receiving outcome selects
normalization. THINGS-EEG2 \citep{gifford2022things,hebart2019things} retains
its four-repeat support and 250-point input: acquisition, preprocessing and
input length change with population, while stimuli are shared.

\subsection{Models, stopping and paired training}
The BVSA \texttt{EEGProject} MLP \citep{liu2026bvsa} has separate image and
text branches: flattened EEG maps linearly to 1,024 dimensions, followed
by a residual GELU--linear--dropout block and LayerNorm (dropout 0.3).
Image outputs are unit-normalized. Branch independence lets the image
intervention leave text-parameter updates unchanged.

For each participant and seed (2025, 2026 and 2027) we first train a
guide using BVSA's dynamic image targets and common text targets. The guide
selects an image feature at each epoch from nine Gaussian blur variants.
For $224\times224$ images, the three center-size settings $(0,0.5,1)$ cross
the three kernel sizes $(45,51,57)$ using the exponential profile with
parameter $g=3$. Text and image scores select the center and kernel,
respectively, starting at the middle settings.

For each branch and image, initialize a running score $m=1$.
Given the paired logit $d$ before the optimizer step, update
$m\leftarrow0.7m+0.3d$. Let $\mu$ and $s$ be the batch mean and sample
standard deviation of the updated running scores for that branch.
For the next visit, select the smallest setting if $d>\mu+1.644854s$,
the largest if $d<\mu-1.644854s$, and the middle otherwise. The threshold
is applied to the current logit, not to its running average.

The guide's stopping epoch
minimizes unblurred-image selection loss over at most 50 epochs, with earliest
tie-breaking. References and receiving arms inherit this epoch; they do not
select their own best downstream score. AdamW \citep{loshchilov2019adamw}
uses learning rate and decay $10^{-4}$, batch 1,024 with a 544-image tail,
and deterministic float32 execution. Arms pair initialization, batches,
dropout, text targets and epoch count. Loss weights are one half for image
and one half for unchanged symmetric text contrastive loss. The image scale
is fixed below; the text scale remains trainable. Receiving scores do not
retune these choices. CNN and visual departures are specified in
Appendix~\ref{app:scope}.

\subsection{Decision rule and inference}
Let $q_{sci}$ be the image-head output for seed $s$, concept $c$ and image
position $i$. For each fold $i$, construct all concept templates as
\[
 t^{(-i)}_{sc}=\operatorname{unit}\!\left(
 \frac19\sum_{j\ne i}\operatorname{unit}(q_{scj})\right),\qquad
 C_{sicd}=\operatorname{unit}(q_{sci})^\top t^{(-i)}_{sd}.
\]
Position $i$ is excluded from every candidate template, not only the correct
one. No teacher image/text features enter these scores. Average cosine
matrices across seeds before ranking: $\bar C_{icd}=\frac13\sum_s C_{sicd}$.
With $N_>$ incorrect scores strictly above the correct score and $N_=$ tied,
\[
 r=1+N_>+N_=/2,\qquad \rho=1-(r-1)/165,\qquad
 J=\operatorname{mean}_{c,i}\rho_{ci}.
\]
Chance is 0.5. Images and concepts have equal weight; neither per-seed rank
averaging nor cross-seed coordinate averaging implements this estimand.
Each model supplies its own queries and templates, so the fixed rule tests
cross-image neural ranking rather than a fixed external consumer.

Each participant supplies one paired effect. Early component, NR/MC, CNN
and DINO comparisons use 20,000 paired participant-bootstrap resamples and
percentile 95\% intervals. Campaign-specific frozen streams explain small
endpoint differences for reused means. Later TC/$X_2$/state tests use 19
participants after predictor development on one participant, with $t$95
intervals (df 18). THINGS uses six participants (df 5); visual experiments
use five paired seeds (df 4), conditional on the benchmark. Seeds, images
and trials do not increase the participant sample size.

A required EEG cell qualifies if population intervals for rank above chance
and correct-minus-cyclic-wrong assignment both exclude zero positively.
The wrong control shifts concept assignments by one without changing scores
or models. All planned participants remain; qualification does not require
positive adoption or every participant to have a positive individual effect.
Family corrections and ordered tests are stated with each result.

\paragraph{Qualification boundary.}
Earlier objective--readout work used a separate 200-concept gallery,
independent-repeat margins/ranks and eight reverse-control families. That
stronger qualification is not inherited by the current 166-concept task.
Those historical outcomes are not pooled with the present effects or used
to increase their sample size.

\section{Target construction and intervention implementation}
\label{app:sharpening-detail}

\subsection{Targets fixed before receiving training}
\paragraph{Reference $U$.}
For a guide stopping at epoch $E$, let $V_e$ contain the unit targets actually
used for all fitting images at epoch $e$. Row-normalize
$M=E^{-1}\sum_{e=1}^E V_e$ to obtain $U$. Each participant/seed uses its own
selected-prefix history, not a terminal marginal or another guide. This
normalization changes the first moment, so raw-mean/$U$ comparisons do not
isolate variance alone.

\paragraph{Diagonal targets.}
For fitting outputs $q_{cij}$ of the partition-trained $U$ model, rank
coordinates using
\[
 F_j=\frac{\operatorname{Var}_c(\bar q_{cj})}
 {\mathbb E_{c,i}(q_{cij}-\bar q_{cj})^2+10^{-12}},\qquad
 D_\pm=\operatorname{diag}\!\left(e^{\pm(\log2)h_j/2}\right),\qquad
 Z_\pm=U D_\pm\frac{\|U\|_F}{\|UD_\pm\|_F}.
\]
Stable sorting breaks ties by coordinate index; $h_j=+1$ for the top 512
coordinates and $-1$ for the other 512. The resulting $T_+,T_-$ have a 2:1
multiplier ratio and match total squared energy, but not individual row or
gradient norms. Store float32 targets without row renormalization.
$T_{\rm img}$ applies the same Fisher ranking to unit, unblurred fitting-image
teacher features, then applies the same diagonal/energy rule to each $U$.
Its direction uses no receiving outcome; its pre-fit criterion amendment is
reported in Appendix~\ref{app:image-direction}.

\paragraph{Natural targets.}
$X$ is the unit unblurred OpenCLIP ViT-H/14 feature. For $X_2$, bicubically
resize RGB images to shorter side 256, take four corner and one center
$224\times224$ crops, unit-normalize their embeddings, average, then
normalize again. Only fitting images enter construction. The recipe was
chosen after the $X$ discovery and frozen before $X_2$ fits.
Prototype $P$ is the unit-normalized mean of a fitting concept's ten unit
$X$ vectors, shared by its images. Its adoption reference is $X$; other
main EEG interventions use $U$.

\subsection{Matched loss and prescribed fields}
For unit student rows $r_i$, fixed target rows $z_i$ and $s_{ij}=r_i^\top z_j$,
\[
 P_a(\mathbf R,Z)=\frac{1}{2na}\left[
 \sum_i\log\sum_j e^{as_{ij}}+\sum_j\log\sum_i e^{as_{ij}}\right].
\]
The image loss is $L_\lambda=(2n)^{-1}\sum_i\|r_i-z_i\|^2+
\lambda P_a(\mathbf R,Z)$. Through unit normalization, the squared term has
the same parameter gradient as attraction $-n^{-1}\sum_i r_i^\top z_i$.
For $\lambda=1$, this equals the symmetric cross-entropy gradient divided
by $a$. Both row/column softmaxes include the paired entry, so fixed
explicit attraction does not fix the net positive-pair gradient.
The image scale is $a=\log(1+1/0.07)\sqrt{1024}=87.2613979330$, an
initialization-based rule, not an exact match to all historical raw logits.
Partition insertion does not match gradient norms.

\paragraph{FULL and NR.}
FULL uses its own current weights $W(\mathbf R_t,Z)$ from
Equation~\ref{eq:candidate-weights}. NR substitutes $U$ only in that input:
\[
 g_{\rm image}^{\rm NR}=
 \frac{\mathbf R-Z+W(\mathbf R,U)Z}{n}.
\]
The radial $\mathbf R$ term vanishes through the unit-output Jacobian.
Weights are recomputed at every step and held constant during backpropagation;
normalization and network derivatives remain. The receiver's evolving outputs
still change later weights. This is a prescribed gradient field, without a
claim of a conservative replacement loss. At $Z=U$, NR reproduces FULL,
enabling reference reuse. Equation~\ref{eq:finite-forcing} identifies its
same-state change; it does not decompose different finite trajectories into
causal shares or predict adoption.

\paragraph{MC: match actual parameter displacement.}
MC computes a FULL AdamW proposal using its own moments, preconditioning
and decoupled decay, then applies
\[
 \Delta\theta_{\rm MC}=
 \frac{\|\Delta\theta_{\rm NR}\|_2}
      {\|\Delta\theta_{\rm FULL}^{\rm MC}\|_2}
 \Delta\theta_{\rm FULL}^{\rm MC}.
\]
The donor is the paired NR step, not a fitted schedule. MC retains its own
moments and image-update direction. Text/scale updates remain paired. With
independent neural branches, matching image norm also matches total norm,
but does not preserve the concatenated image-plus-text direction. A zero
proposal with nonzero donor is an error, not an epsilon fallback. Traces
check float32 rounding. BatchNorm buffers are outside the match; visual
experiments match backbone and both heads together.

\paragraph{TC: reference-informed temperature projection.}
For each row and column separately, with reference probabilities $p_0$ and
target logits $\ell$ evaluated at the receiver's current outputs, fit
\[
 \beta^*=\arg\min_{\beta\geq0}
 \operatorname{KL}\!\left(p_0\,\|\,\operatorname{softmax}(\beta\ell)\right).
\]
Use zero for a boundary solution; otherwise bracket and bisect, checking the
probability-moment residual. Failure to resolve a finite bracket is an error.
Logit centering/scaling conditions the solve without changing the family.
Average projected row/column distributions to form $\Pi(\mathbf R,Z;U)$.
TC backpropagates $(\mathbf R-Z+\Pi Z)/n$ with stopped weights and then
matches its actual image-parameter displacement to NR. Scalars change
concentration but cannot arbitrarily reorder logits. TC is a combined
reference-informed projection and step-length treatment.

\section{Figure 2: does the same target change adoption?}
\label{app:matched-partition}

Table~\ref{tab:matched-partition} gives the complete component and NR/MC
contrasts. The tests hold the target tensors and paired training fixed;
only the stated loss component or weight input changes.

\begin{table}[htbp]
\centering\small
\caption{\textbf{Support for Figure 2.} Panel (a): normalized-rank effects
$\times10^3$, with frozen participant-bootstrap 95\% intervals. Panel (b):
unscaled normalized rank for the separate NR/MC experiments. All use
20 participants and three nested seeds. Bootstrap streams differ across
campaigns, so reused FULL means have slightly different interval endpoints.
Natural $X$ in panel (b) is the original 20-participant NR test, not the later
19-participant TC discovery.}
\label{tab:matched-partition}
\setlength{\tabcolsep}{2pt}
\begin{tabular}{lccc}
\toprule
\multicolumn{4}{l}{(a) Matched component insertion: $T_+$ primary; $T_-$ companion; $T_{\rm img}$ new direction}\\
Effect & $T_+$ & $T_-$ & $T_{\rm img}$ \\
\midrule
$D_0$ & $+10.620\ [9.114,12.157]$ & $-14.120\ [-15.884,-12.075]$ & $+7.355\ [6.046,8.808]$ \\
$D_1$ & $-6.610\ [-7.768,-5.323]$ & $+7.919\ [6.247,9.487]$ & $-2.947\ [-3.639,-2.198]$ \\
$I=D_1-D_0$ & $-17.230\ [-19.261,-14.980]$ & $+22.039\ [18.613,25.001]$ & $-10.302\ [-11.905,-8.686]$ \\
\bottomrule
\end{tabular}
\medskip
\begin{tabular}{lcc}
\toprule
\multicolumn{3}{l}{(b) Direct target-input intervention and its natural-target boundary}\\
Contrast & $T_+$ & Natural $X-U$ \\
\midrule
$D_{\rm FULL}$ & $-0.006610\ [-0.007783,-0.005325]$ & $-0.002009\ [-0.004452,+0.000466]$ \\
$D_{\rm NR}$ & $+0.002438\ [+0.001847,+0.003024]$ & $-0.005382\ [-0.011328,+0.000011]$ \\
$D_{\rm MC}$ & $-0.006642\ [-0.007809,-0.005360]$ & $-0.005369\ [-0.009175,-0.001669]$ \\
$R={\rm NR}-{\rm FULL}$ & $+0.009048\ [+0.007364,+0.010538]$ & $-0.003373\ [-0.008137,+0.001113]$ \\
$S={\rm NR}-{\rm MC}$ & $+0.009079\ [+0.007413,+0.010557]$ & $-0.000013\ [-0.002922,+0.002803]$ \\
\bottomrule
\end{tabular}
\end{table}

\subsection{Matched component and direct intervention}
The sole component primary was specified before new reference training:
$D_0(T_+)>0$, $D_1(T_+)<0$ and $I(T_+)<0$, with two-sided participant-bootstrap
95\% intervals and qualified reference/$T_+$ cells. Partition-free fits are
reused; new partition-present references qualify before transformed fits.
$T_-$ and teacher readouts are companions, not replacement primaries.
The primary passes, with signs 20/20, 19/20 and 20/20; $T_-$ reverses each
direction in 20/20. All six neural and 18 teacher cells qualify. This establishes
component sufficiency under the matched protocol, not its necessity or a
universal disadvantage of contrastive training.

\paragraph{NR beyond matched step length.}
\label{app:weight-intervention}
After FULL was known, the $T_+$ intervention required qualified reference,
FULL, NR and MC cells, and positive intervals for NR adoption, NR--FULL and
NR--MC. All pass, each with positive signs in 19/20. MC need not itself
have resolved negative adoption. Its failure to reproduce the gain excludes
the tested length change alone, without holding future optimizer states or
trajectories fixed. The natural $X-U$ extrapolation was specified before
these fits, conditional on their success. It qualifies but all three effects
remain unresolved (Table~\ref{tab:matched-partition}b); this is distinct from
the later 19-participant TC discovery.

\subsection{Image-selected recurrence and failed quantitative prediction}
\label{app:image-direction}
$T_{\rm img}$ changes the coordinate-selection rule while retaining neural
source history in $U$ and stopping. The original gate required three resolved
forecast directions; it failed because partition-forward
$F_1=+0.000323$ $[-0.000995,+0.001645]$ spanned zero. No transformed fit ran
under that gate. After reference outcomes, but before receiving fits, an
amendment retained targets/forecasts and separated actual reversal from
quantitative prediction. The reversal passes with signs 20/20, 19/20 and
20/20 (Table~\ref{tab:matched-partition}a).

Forecasts apply forward/inverse diagonal maps to individual reference outputs,
normalize, then rebuild templates. The ordered inverse-forecast test does
not establish lower participant-mean error than zero or forward following:
MSE is $2.4864183\times10^{-5}$, with reductions
$-1.3469472\times10^{-5}$
$[-3.5376650\times10^{-5},+2.4113652\times10^{-6}]$ and
$-5.9504772\times10^{-6}$
$[-2.3610719\times10^{-5},+8.8976856\times10^{-6}]$, respectively.
Concept MSEs are $0.001252107$ (inverse) and $0.001141560$ (forward),
versus $0.000243550$ for zero; both are worse in 20/20. Directional recurrence
therefore does not validate a finite-training prediction law. An earlier
qualified natural-$X$ matched-component test also left its neural interaction
unresolved; the present component reversal is specific to the tested
rescaled targets.

\section{Figure 3: target-dependent treatment and prediction limits}
\label{app:response-discriminator}

All comparisons below use 19 participants, three nested seeds and participant
$t$95 intervals. The prospective contrasts, discovery contrasts and
quantitative forecast check answer different questions.

\begin{table}[htbp]
\centering\small
\caption{\textbf{Support for Figure 3.} Panel (a) uses normalized rank
$\times10^3$; only its first two rows are ordered prospective tests. Panels
(b,c) use unscaled normalized rank. Natural $X$ adoption is discovery evidence;
the first four $X_2$ rows are ordered prospective tests. Remaining intervals
are nominal. $H={\rm NR}-{\rm TC}$, so negative $H$ favors TC.}
\label{tab:response-discriminator}
\label{tab:x2-policy}
\setlength{\tabcolsep}{4pt}
\begin{tabular}{lrrl}
\toprule
\multicolumn{4}{l}{(a) Frozen response discrimination; forecasts precede new TC fits}\\
Contrast & Forecast & Observed & 95\% interval \\
\midrule
$H(T_+)$ & $+7.371$ & $+4.599$ & $[+3.443,+5.755]$ \\
$H(T_+)-H(X)$ & $+7.335$ & $+18.416$ & $[+14.995,+21.836]$ \\
$H(X)$ & $+0.037$ & $-13.817$ & $[-16.472,-11.161]$ \\
\bottomrule
\end{tabular}
\medskip
\begin{tabular}{lrr}
\toprule
\multicolumn{3}{l}{(b) Adoption discovery and control increments for natural $X$}\\
Contrast & Mean & 95\% interval \\
\midrule
$D_{\rm FULL}$ & $-0.002075$ & $[-0.004933,+0.000782]$ \\
$D_{\rm NR}$ & $-0.005169$ & $[-0.011775,+0.001438]$ \\
$D_{\rm MC}$ & $-0.005238$ & $[-0.009649,-0.000828]$ \\
$D_{\rm TC}$ & $+0.008648$ & $[+0.003530,+0.013766]$ \\
TC--FULL & $+0.010723$ & $[+0.006282,+0.015164]$ \\
TC--NR & $+0.013817$ & $[+0.011161,+0.016472]$ \\
TC--MC & $+0.013886$ & $[+0.011099,+0.016674]$ \\
\bottomrule
\end{tabular}
\medskip
\begin{tabular}{lrrr}
\toprule
\multicolumn{4}{l}{(c) Frozen five-crop $X_2$ recurrence}\\
Contrast & Mean & 95\% interval & Positive \\
\midrule
$H={\rm NR}-{\rm TC}$ & $-0.01424492$ & $[-0.01718284,-0.01130700]$ & 0/19 \\
$D_{\rm TC}$ & $+0.01030015$ & $[+0.00526775,+0.01533254]$ & 15/19 \\
TC--MC & $+0.01337273$ & $[+0.01082061,+0.01592484]$ & 19/19 \\
TC--FULL & $+0.01065218$ & $[+0.00644586,+0.01485850]$ & 18/19 \\
$D_{\rm FULL}$ & $-0.00035203$ & $[-0.00303138,+0.00232732]$ & 8/19 \\
$D_{\rm NR}$ & $-0.00394477$ & $[-0.01051473,+0.00262519]$ & 10/19 \\
$D_{\rm MC}$ & $-0.00307258$ & $[-0.00726686,+0.00112170]$ & 6/19 \\
\bottomrule
\end{tabular}
\end{table}

\subsection{Prospective contrasts and natural-target discovery}
After development on one participant, the response formula was fixed for
19 whose FULL/NR/MC outcomes were already exposed. Its retrospective gate
required positive concept-MSE gains over zero for both historical FULL
responses and $\widehat H(T_+)>\delta$,
$\widehat H(T_+)-\widehat H(X)>\delta$, with $\delta=1/(10\times165)$.
This passed before new TC fits; it was not independent predictor validation.

The ordered new tests $H(T_+)>0$ and $H(T_+)-H(X)>0$ pass, with signs
18/19 and 19/19. All required cells qualify. The unpredicted $H(X)<0$
holds in 19/19; positive TC adoption (15/19) and its control increments
are discoveries with nominal intervals. On $T_+$, NR adoption is
$+0.002408$ $[+0.001733,+0.003082]$, while TC adoption is
$-0.002191$ $[-0.003014,-0.001368]$. Thus treatment preference crosses,
but unresolved FULL adoption on $X$ precludes a strict FULL-to-TC reversal.

\subsection{Prospective five-crop recurrence}
\label{app:x2-policy}
After the $X$ discovery, the $X_2$ recipe and four tests were fixed before
new FULL/NR/MC/TC fits. The targets were sealed before training and all fits
before endpoint reduction. Teacher, participants, seeds, stopping, text branch
and decision stay fixed; $U$ references are reused and TC uses the actual
NR norm donor. Ordered tests $H(X_2)<0$, $D_{\rm TC}>0$, TC--MC$>0$ and
TC--FULL$>0$ all pass (Table~\ref{tab:x2-policy}c); all cells qualify with
positive chance/wrong advantages in 19/19. FULL/NR adoption remain unresolved.
This extends construction within the same exposed setting, not population,
teacher or task; the crop recipe was not derived from the predictor.

\subsection{What the predictor computes and where it fails}
\label{app:revision-response-detail}
Along $Z(\alpha)=U+\alpha(Z-U)$ without intermediate renormalization,
differentiate parameters and both AdamW moments at $\alpha=0$:
\[
 \dot s_{t+1}^a=D_s\Phi_a(s_t^0,U)\dot s_t^a+
                  D_Z\Phi_a(s_t^0,U)[Z-U].
\]
$\Phi_a$ is the complete arm update. FULL includes all three forcing terms
in Equation~\ref{eq:finite-forcing}; NR omits only direct target reweighting.
MC/TC propagate their optimizer responses and the derivative of the NR
norm donor. For TC at the identity, $p=\operatorname{softmax}(\ell)$ and
interior $\beta=1$ give
$\dot\beta=-\operatorname{Cov}_p(\ell,\dot\ell)/\operatorname{Var}_p(\ell)$
when logit variance is positive. Here $\dot\ell$ is the row/column direct
perturbation $a\mathbf R_t^0(Z-U)^\top$; state effects enter $D_s\Phi_a$.
The predictor models donor response; it does not read the actual receiving
NR norms later supplied to TC.

Extrapolate with $\widehat q_a=\operatorname{unit}(q_0+\dot q_a)$,
rebuild query-excluded templates, then average seed scores before ranking.
No amplitude or postrun coefficient is fitted. Finite-difference checks and
exact reference replay validate implementation, not finite-intervention
prediction. Differentiating through training itself is established
\citep{maclaurin2015hypergrad,franceschi2017hypergrad}.

Concept-level $H$ MSE is $0.000064482$ versus zero-change $0.000163233$
for $T_+$ (60.5\% lower; 19/19 improve), but $0.001686457$ versus
$0.001474973$ for $X$ (14.3\% higher; 19/19 worsen). Participant-mean
aggregation does not replace this prespecified finer-grained check.
Postrun residuals $e_a=D_a-\widehat D_a$ locate the missed arm:
$e_{\rm NR}=+0.002275$ $[-0.003141,+0.007691]$ and
$e_{\rm TC}=+0.016129$ $[+0.011076,+0.021181]$; this is not an operational
repair or a unique causal explanation.

\paragraph{Postrun response repairs remain insufficient.}
\label{app:response-layers}
Finite-forcing/one-step-AdamW variants retained the reference-state Jacobian.
The optimizer-aware exact-forward variant predicts $H(X)=-0.014381$ but
TC adoption $-0.078262$, versus the observed positive value. A common
adoption error $-0.087192$ (19/19 negative) cancels in the difference;
concept $H$ MSE is still 11.33 times zero for $X$ and 56.66 times for $T_+$.
Recovering preference direction therefore does not explain adoption or
repair quantitative prediction.

\section{Figure 4: does the state supplying weights matter?}
\label{app:weight-factorial}

For fixed supervised $Z=X_2$, the original operator $W$ receives two inputs:
\[
\begin{array}{c|cc}
 & Z\text{ as weight input} & U\text{ as weight input}\\\hline
\text{receiving state} & A:\ W(\mathbf R_t^A,Z)Z & B:\ W(\mathbf R_t^B,U)Z\\
\text{reference state} & C:\ W(\mathbf R_t^U,Z)Z & D:\ W(\mathbf R_t^U,U)Z.
\end{array}
\]
The synchronized $U$ learner has paired initialization, batches, dropout and
steps but its own trajectory. It supplies weights only; each receiver retains
its attraction, parameters and normalization Jacobian. This changes the
numerical state input, not merely gradient detachment. All four cells use
native AdamW with unmatched step lengths, not TC's projected operator.

The design followed the $X_2$ A/B outcomes. Exact parameter, optimizer-state
and trajectory equivalence permits their reuse; C/D are new, with fixed
training before their outcomes. The nondirectional primary tests
$\Gamma=(A-B)-(C-D)$ by participant $t$95. A--C and B--D use $t$97.5
for their two-test family; simple/adoption effects are nominal $t$95.
All five required cells qualify; C's wrong-assignment advantage is positive
in 18/19, with a positive population interval.

\begin{table}[htbp]
\centering\small
\caption{\textbf{Support for Figure 4.} Original-$W$ factorial in normalized
rank. $D_a=J_a-J_U$. Positive counts use the displayed orientation.
The interaction is tested directly; it does not require two individually
resolved simple effects of opposite sign.}
\label{tab:weight-factorial}
\begin{tabular}{lrrcr}
\toprule
Contrast & Mean & Interval & $t$ coverage & Positive \\
\midrule
$A-B$ & $+0.003593$ & $[-0.001733,+0.008919]$ & 95 & 11/19 \\
$C-D$ & $-0.056733$ & $[-0.075156,-0.038310]$ & 95 & 0/19 \\
$\Gamma=(A-B)-(C-D)$ & $+0.060326$ & $[+0.038233,+0.082418]$ & 95 & 18/19 \\
$A-C$ & $+0.075901$ & $[+0.048600,+0.103203]$ & 97.5 & 19/19 \\
$B-D$ & $+0.015576$ & $[+0.010501,+0.020650]$ & 97.5 & 18/19 \\
$D_A$ & $-0.000352$ & $[-0.003031,+0.002327]$ & 95 & 8/19 \\
$D_B$ & $-0.003945$ & $[-0.010515,+0.002625]$ & 95 & 10/19 \\
$D_C$ & $-0.076253$ & $[-0.100701,-0.051806]$ & 95 & 1/19 \\
$D_D$ & $-0.019520$ & $[-0.028090,-0.010951]$ & 95 & 2/19 \\
\bottomrule
\end{tabular}
\end{table}

The direct interaction resolves (18/19 positive), while $A-B$ remains
unresolved and $C-D$ is negative in 19/19. Figure~\ref{fig:input-interaction}
uses the opposite simple-effect orientation so positive values favor $U$.
Both C/D have negative adoption: D improves on C without exceeding reference
supervision. This identifies input interaction, leaving magnitude and
optimizer dynamics as possible mechanisms.

\paragraph{Separate TC state substitution.}
\label{app:tc-feedback}
For known $T_+$ and $X$, replace $\Pi(\mathbf R_t,Z;U)Z$ by
$\Pi(\mathbf R_t^U,Z;U)Z$, retaining attraction and the same NR norm donor.
Only reference-state outcomes are new. The two $X$ co-primary $t$97.5
intervals give live-minus-reference-state $K_X=+0.070302$
$[+0.048529,+0.092075]$ and reference-state adoption $-0.061654$
$[-0.087218,-0.036090]$. All 19 lose performance; the 15 previously
positive adopters cross below reference, not 19 individual sign reversals.
The $T_+$ companion has a larger state increment $+0.084276$
$[+0.062733,+0.105819]$ and reference-state adoption $-0.086467$
$[-0.108416,-0.064518]$ (nominal $t$95); live adoption is already negative.
Both new cells qualify. Thus state contribution is neither $X$-specific nor
sufficient for adoption; this matched-length TC comparison is not a cell of
the original-$W$ factorial or an identification of the predictor's unique error cause.

\section{Table 1: scope and adoption boundaries}
\label{app:scope}

Main Table~\ref{tab:scope-ledger} reports the S/R/adoption contrasts for
these settings. We give the additional design information and boundary
contrasts here, without repeating that table. These changes in target,
architecture, population and consumer are not interchangeable replications.

\subsection{Target selection and architecture}
\label{app:weight-selection-transfer}
After $T_{\rm img}$ FULL and the $T_+$ intervention were known, NR/MC were
fixed under the unchanged MLP protocol. S/R resolve (18/20 positive each),
but adoption does not; all task cells qualify. This extends intervention
gain within the diagonal family, not positive adoption.

\paragraph{CNN extension.}
\label{app:weight-architecture}
ShallowNetBVSA receives identical targets, $17\times200$ inputs and stopping
budgets. Its existing projection maps 1,040 features to 1,024; convolution,
BatchNorm, ELU, pooling and dropout 0.5 differ from the MLP. Capacity is not
matched. References qualify before receiving fits; the S$\to$R$\to$adoption
sequence passes, with positive counts 18/20, 18/20 and 15/20. All four neural
and 12 teacher cells qualify. FULL adoption $-0.000892$
$[-0.002023,+0.000518]$ and MC adoption $-0.000475$
$[-0.001648,+0.000990]$ remain unresolved, precluding a strict FULL reversal.
BatchNorm buffers are not norm-matched.

\subsection{New participants and the temperature comparison}
\label{app:rt1-tc}
THINGS-EEG2 participants 05--10 are disjoint from Alljoined but share stimuli
and source-informed target design. Each uses its own guide, stopping and
fitting-derived diagonal; all cells qualify. The order is S$>0$, R$>0$,
I$<0$, then adoption$>0$. S/R resolve (6/6 positive), but
$I=+0.000531$ $[-0.001019,+0.002081]$, so adoption is nominal and unresolved.
Partition-free adoption is $-0.002218$ $[-0.003369,-0.001067]$ and FULL
adoption $-0.001687$ $[-0.002299,-0.001074]$. Thus intervention gain
transfers, while component reversal and positive adoption do not resolve.

A separately specified TC test gives $H={\rm NR}-{\rm TC}=+0.000106$
$[-0.000487,+0.000700]$ ($t$95). The prespecified equivalence margin is
$\pm1/(10\times165)=\pm0.000606061$; $t$90 interval
$[-0.000358560,+0.000571534]$ lies inside it. This establishes mean-score
equivalence at that precision, not equivalent representations or temperature
rules generally. TC adoption is $-0.000518$ $[-0.001062,+0.000025]$;
TC--MC is $+0.001142$ $[+0.000463,+0.001821]$ and TC--FULL
$+0.001168$ $[+0.000526,+0.001811]$. The transport result does not identify
a unique NR advantage over TC.

\subsection{Fixed external consumer and prototype targets}
\label{app:weight-natural-prototype}
\label{app:prototype-missing-cell}
The $X\to P$ intervention keeps the 20-participant MLP protocol. Before
receiving outputs, an orthogonal map from source teacher features to DINOv2-L
\citep{oquab2024dinov2} and a 166-concept DINO gallery are fixed. The map
uses 1,654 source concepts including exposed selection concepts; this is not
unseen-concept evaluation. Seed cosine matrices are averaged before top-1,
with fractional tie credit. Candidate vectors are external to the receivers.

All cells qualify. Top-1 S/R resolve but adoption does not; reference/NR
accuracies are 1.38554\%/1.39458\% (chance $1/166=0.6024\%$).
The rank companion gives S $+0.005938$ $[+0.005020,+0.006887]$,
R $+0.005213$ $[+0.004352,+0.006100]$, but adoption $-0.002739$
$[-0.004880,-0.000474]$. A control masks off-diagonal same-class candidates;
identical within-class prototypes make FULL's attraction agree with the
multi-positive attraction gradient. NR exceeds masking by $+0.12651$ pp
$[+0.06325,+0.19277]$, nominal because unresolved adoption blocked its
ordered test.

A later exposed-condition diagnostic adds partition-free fits. Top-1
$D_0=-0.003012$ pp $[-0.054217,+0.045181]$ and
$I=-0.084337$ pp $[-0.195783,+0.030120]$ are unresolved; rank
$D_0=-0.005673$ $[-0.006919,-0.004422]$ and
$I=-0.002279$ $[-0.003929,-0.000581]$ are negative.
Table~\ref{tab:adoption-accounting} shows why positive R need not offset
the reference-relative deficit; its identity is arithmetic, not causal shares.

\begin{table}[htbp]
\centering\small
\caption{Endpoint accounting, $D_{\rm NR}=D_0+I+R$, using the frozen means.
Neural/DINO-rank rows are $\times10^3$; top-1 is pp. This table organizes
the outcomes, not mediation shares or new hypothesis tests. Component and intervention intervals are in Table~\ref{tab:matched-partition},
main Table~\ref{tab:scope-ledger} and the prototype paragraph above.}
\label{tab:adoption-accounting}
\begin{tabular}{lrrrr}
\toprule
Target / endpoint & $D_0$ & $I$ & $R$ & $D_{\rm NR}$ \\
\midrule
$T_+$ / neural rank & $+10.620$ & $-17.230$ & $+9.048$ & $+2.438$ \\
$T_{\rm img}$ / neural rank & $+7.355$ & $-10.302$ & $+2.896$ & $-0.051$ \\
$P$ / fixed-DINO top-1 pp & $-0.003$ & $-0.084$ & $+0.096$ & $+0.009$ \\
$P$ / fixed-DINO rank & $-5.673$ & $-2.279$ & $+5.213$ & $-2.739$ \\
\bottomrule
\end{tabular}
\end{table}

\subsection{Visual classification: competence, readout and training CE}
\label{app:vision-boundary}
\label{app:competent-vision}
CIFAR-100 \citep{krizhevsky2009cifar} uses 40,000 fitting, 10,000 development
and the official 10,000 test images. Frozen ViT-H supplies unit original-image
$U$ and normalized mean original/flipped features $Z$. Five seeds 2025--2029
pair initialization, order and augmentation. Final checkpoints precede each
terminal test reduction, but later designs inherit benchmark exposure.
Table~\ref{tab:visual-boundary} retains all stages and direct moderator tests.

\begin{table}[htbp]
\centering\small
\caption{The bounded visual sequence: classification-accuracy differences
in pp, paired-seed $t$95 (df 4). All S, R and adoption intervals span zero.
Later rows are exposed-benchmark diagnostics, not independent replications.
Signs in parentheses count positive seeds. Moderator intervals are direct
paired contrasts, not comparisons of significance labels.}
\label{tab:visual-boundary}
\setlength{\tabcolsep}{3pt}
\begin{tabular}{lccc}
\toprule
Apparatus / consumer & S & R & $D_{\rm NR}$ \\
\midrule
Initial fixed ridge & $-0.026$ & $+0.066$ & $+0.044$ \\
 & $[-.494,+.442]$ & $[-.252,+.384]$ & $[-.317,+.405]$ \\
Competent learned head & $-0.130$ (1/5) & $+0.004$ (2/5) & $-0.094$ (2/5) \\
 & $[-.302,+.042]$ & $[-.326,+.334]$ & $[-.474,+.286]$ \\
Same fits, fixed prototypes & $-0.310$ (1/5) & $-0.106$ (2/5) & $-0.166$ (2/5) \\
 & $[-.876,+.256]$ & $[-.375,+.163]$ & $[-.599,+.267]$ \\
No CE, fixed prototypes & $-0.014$ (2/5) & $+0.140$ (5/5) & $+0.096$ (4/5) \\
 & $[-.362,+.334]$ & $[-.039,+.319]$ & $[-.211,+.403]$ \\
\midrule
\multicolumn{2}{l}{Fixed minus learned: $M_S$} & $-0.180$ (2/5) & $[-.638,+.278]$ \\
\multicolumn{2}{l}{No-CE minus CE: $M$} & $+0.296$ (3/5) & $[-.424,+1.016]$ \\
\bottomrule
\end{tabular}
\end{table}

\paragraph{Training and competence.}
The initial ResNet-20 fixed-ridge experiment used seven arms and 60 epochs.
Teacher development accuracy was 89.32\%; reference mean 10.472\% passed
its original mean-10\%/each-seed-1\% gate. Its unresolved effects remain
valid under that weak gate.

The later CIFAR ResNet-18 \citep{he2016resnet}, selected before $X_2$/factorial
outcomes, uses a $3\times3$, stride-one stem without initial maxpool,
512-dimensional pooled features, a biased linear 1,024-dimensional unit
feature head and a separate biased 100-class head. Its loss combines label
CE, half mean squared feature error and symmetric partition at scale 10.
Training uses 200 epochs, batch 128 (tail 64), AdamW learning rate .001,
decay .0001, betas $(.9,.999)$, epsilon $10^{-8}$, epochwise cosine decay
without warmup, float32, padded random crops and horizontal flips. Cached
teacher targets stay attached to image IDs; no best-checkpoint selection occurs.
MC matches backbone and both heads' actual NR displacement, including
label-loss and decay contributions, while retaining its own moments.

Teacher development must reach 80\%; reference and receiving arms must have
mean accuracy at least 50\%, each seed at least 40\%, and finite outputs.
All pass; reference development mean is 73.50\%. Test means are 73.752\%
(reference), 73.654\% (FULL), 73.658\% (NR), 73.788\% (MC). The ordered
S$\to$R$\to$adoption sequence stops at unresolved S.

\paragraph{Fixed-prototype readout.}
\label{app:fixed-consumer-moderator}
A subsequent frozen diagnostic reads the same feature-head checkpoints with
unit class prototypes formed from the 400 fitting $U$ images per class.
No development/test features, receiving outputs or new probe fit the consumer;
maximum inner product predicts class. Reference development mean 68.952\%
(minimum 68.670\%) passes its mean-20\%/each-seed-10\% gate. Both
$S_{\rm fixed}>0$ and direct $M_S=S_{\rm fixed}-S_{\rm learned}>0$ remain
unresolved. The heads access different interfaces; this is a compatibility
test, not independent information recovery.

\paragraph{Separately frozen no-CE test.}
\label{app:noce-visual-boundary}
The preceding failed gate closed the conditional follow-up. A separate
post-stop diagnostic was then frozen before new no-CE fits: remove training
CE while retaining targets, split, network (including the unused class head),
optimizer, 200 epochs and fixed prototypes. Labels still construct prototypes
and evaluate the task. New reference development mean 69.972\% (minimum
69.590\%) passes mean 63.952\% (previous mean minus five pp) and each-seed
10\% thresholds. MC uses this new NR donor.

The order is S, $M=S_{\rm noCE}-S_{\rm CE}$, R, then adoption, with
fixed-consumer CE $S=-0.310$ pp as comparator, not learned-head $-0.130$ pp.
All four intervals span zero individually. R nevertheless has seed effects
$+0.09,+0.16,+0.02,+0.38,+0.05$ pp (5/5 positive); descriptive MC--FULL
is $+0.154$ pp. Neither positive gain beyond MC, equivalence nor a complete
magnitude explanation follows. No further target, seed or consumer was
selected after this result. These tests leave positive visual transfer open
without establishing EEG specificity or general CE irrelevance.

\section{Closest prior, reproducibility and ethics}
\label{app:boundaries}
\label{app:related}
\label{app:prior-collisions}

\subsection{What the contribution adds to existing weighting methods}
DKD, CSD and coordinate-wise contrastive optimization already separate
supervision and weighting \citep{zhao2022dkd,kim2026csd,tian2022coordinate}.
DCL and MACL study coupling and temperature
\citep{yeh2022decoupled,huang2023macl}; SCE/ReSSL supply teacher similarity
distributions \citep{denize2023sce,zheng2021ressl}; RKD/DarkRank transfer
relational structure \citep{park2019relational,chen2018darkrank}.
The present contribution is the same-target adoption counterexample:
retain paired/candidate vectors, replace only the weight input, and cross
the same reference baseline beyond an actual-step-length control.
NR/TC retain reference information in weighting, so their benefits are
conditional on that treatment. It is not novelty for weighting, relational supervision or adaptive temperature.

Teacher--student compatibility and scaling already affect distillation
\citep{qian2025goodteacher,cho2019efficacy,chen2021subspace}; visual-target
adaptation is established in neural decoding
\citep{wu2025ubp,wu2026ats,liu2026bvsa}. Readout switching and recoverability
also constrain representation comparisons
\citep{li2023readoutswitching,kim2026samebenchmark,onoo2026readoutrepresentation,harvey2024decodable}.
Our fixed decision rule still uses model-specific templates; the fixed DINO
test supplies a separate, low-accuracy boundary. The matched component,
NR--MC contrast and unmatched original-$W$ factorial answer different
questions and cannot be combined into unique mediation. Natural-target
prediction fails despite established differentiation-through-training tools
\citep{maclaurin2015hypergrad,franceschi2017hypergrad}; neither a general
adoption law nor a universally superior NR/TC policy is established.

\subsection{Reproducibility materials}
This preprint includes the scoring rule, training interventions and
summary contrasts. Full retraining requires the EEG and image datasets,
upstream models, initial states and target tensors. These assets and model
checkpoints are not bundled here. The study records retain the TC state
experiment's endpoint scores and traces but only selected image checkpoints.
Synthetic checks of gradients, optimizer displacements and training
interfaces serve only to test implementation. Earlier exploratory runs
add no independent participants to the analyses.

\subsection{Ethics}
This work reanalyzes existing de-identified EEG datasets under their
respective licenses. It makes no clinical inference and does not attempt
to identify participants. Neural decoding can create privacy and agency
risks outside controlled research. The conclusions concern group-level
evaluation and training interactions for visual-decoding representations,
not individual intent or unrestricted mental-state decoding.

\end{document}